\documentclass{article} % For LaTeX2e
\usepackage{iclr2027_conference,times}

\usepackage{amsmath,amsfonts,bm}

\def\eqref#1{equation~\ref{#1}}
\def\Eqref#1{Equation~\ref{#1}}
\def\1{\bm{1}}

\DeclareMathAlphabet{\mathsfit}{\encodingdefault}{\sfdefault}{m}{sl}
\SetMathAlphabet{\mathsfit}{bold}{\encodingdefault}{\sfdefault}{bx}{n}

\usepackage{hyperref}
\usepackage{url}
\usepackage{float}
\usepackage{amssymb}
\usepackage{amsmath}
\usepackage{graphicx}
\usepackage{booktabs}
\usepackage{tabularx}
\usepackage{array}
\usepackage{makecell}
\usepackage[table]{xcolor}
\usepackage{algorithm}
\usepackage[noend]{algpseudocode}
\usepackage{booktabs}
\usepackage{placeins}
\usepackage{tcolorbox}
\usepackage{enumitem}
\tcbuselibrary{skins,breakable}

\renewcommand{\arraystretch}{1.2}
\newcolumntype{Y}{>{\centering\arraybackslash}X}
\newcommand{\model}{\text{EviChain}}

\title{Criterion-guided Evidence Chain Composition and Symbolic Reasoning for Parent-Child Interaction Video Assessment}

\author{%
\textbf{
Yutao Sun\textsuperscript{1,*},
Yuxuan Yang\textsuperscript{1,*},
Mengxue Xu\textsuperscript{2,*},
Huayi Wang\textsuperscript{1},
Mengli Cheng\textsuperscript{3},
Xing Shi\textsuperscript{3},
}\\
\textbf{
Jian Wu\textsuperscript{1},
Hongyan Guan\textsuperscript{2,\textdagger},
Haochao Ying\textsuperscript{1,\textdagger}
}\\[3pt]
\textnormal{\textsuperscript{1}Zhejiang University}\\
\textnormal{\textsuperscript{2}Capital Medical University}\\
\textnormal{\textsuperscript{3}Alibaba Group}\\[3pt]
\texttt{yutaosun@zju.edu.cn, haochaoying@zju.edu.cn}
}

\iclrfinalcopy
\begin{document}

\maketitle

\lhead{Preprint}

\begingroup
\renewcommand{\thefootnote}{\fnsymbol{footnote}}
\footnotetext[1]{These authors contributed equally to this work.}
\footnotetext[2]{Corresponding author.}
\endgroup

\begin{abstract}
Parent-child interaction (PCI) video assessment requires linking behavioral observations across time and modalities to verify standardized criteria. 
Existing long-video methods improve access to relevant observations via compression, retrieval, or adaptive inspection, yet relevance alone verifies neither joint criterion satisfaction nor evidence sufficiency.
We introduce \model{}, a framework that combines criterion-guided relational evidence composition with sufficiency-aware three-valued reasoning. 
To assemble jointly verifiable evidence, \model{} compiles each criterion into a Question Logic Program (QLP) that guides constrained composition of complementary multimodal interaction chains, optimizing required-role coverage while penalizing relational conflicts.
To separate behavioral refutation from incomplete observation, \model{} executes the bound QLP under three-valued semantics governed by criterion-specific sufficiency gates, accepting determinate symbolic conclusions while routing only unresolved cases and their predicate-level failure traces to an evidence-conditioned video-language verifier. 
We construct PCI-Bench (243 sessions; 17,739 expert-verified assessments; 73 criteria) and evaluate cross-instrument generalization on an external set with IT-HOME criteria.
\model{} resolves 86.21\% of PCI-Bench assessments symbolically and outperforms all evaluated baselines in accuracy and Macro-F1 (69.90\%/63.75\% on PCI-Bench and 79.76\%/67.34\% on the IT-HOME set).
\end{abstract}

\section{Introduction}
Many fine-grained video assessment tasks require determining whether observed behaviors satisfy predefined criteria. Parent--child interaction (PCI) assessment is a representative setting, where standardized behavioral criteria support developmental evaluation~\citep{barnard1979ncap}. Each criterion specifies an observable behavior and the conditions for judging its presence, which may involve participant roles, target identity, or temporal relations. For example, one criterion asks whether the caregiver smiles or touches the child within five seconds of the child's smile or vocalization; another asks whether the child looks at the caregiver's face or the task materials after a verbal or nonverbal cue~\citep{barnard1989ncast}. These judgments require linking observations across time and modalities~\citep{yu2013joint,suarezrivera2019multimodal}: the criterion determines which behaviors constitute relevant evidence and which relations must be verified.  Computational advances provide useful foundations: HARMONI extracts fine-grained 3D and acoustic measurements from naturalistic caregiver--child videos~\citep{weng2025harmoni}, while evaluations of multimodal foundation models report persistent difficulties with child-initiated eye contact, joint attention, and autism-related micro-behaviors~\citep{shi2025jointattention,kommineni2025autism}. In practice, one multi-minute session is assessed against dozens of criteria with distinct evidence requirements. This setting calls for reusable behavioral observations that can be assembled and verified according to each criterion.

% Recent long-video systems address context length through temporal compression, retrieval, or adaptive frame selection~\citep{shen2025longvu,ma2025drvideo,luo2025videorag,wang2026videoitg}; concurrent work elicits frame-grounded reasoning traces or lets agents inspect clips on demand~\citep{ghazanfari2026cof,zhang2025dvd,yang2026longvt}. These advances improve access to video evidence, but PCI assessment poses two further challenges. First, the evidence needed to assess an interaction is often distributed across time and modalities. Retrieving individually relevant segments does not establish whether the observed behaviors involve the required participants, refer to the same target, and satisfy the prescribed temporal relations. Assessment therefore requires assembling complementary observations and verifying these constraints jointly. Second, relevant behavioral cues may be missed in long videos, leaving the evidence incomplete. An unobserved child response, for example, does not establish that the child failed to respond. A negative judgment thus requires sufficient observations to rule out the behavior specified by the criterion; otherwise, the available evidence remains inconclusive.
Recent long-video systems address context length through temporal compression, retrieval, or adaptive frame selection~\citep{shen2025longvu,ma2025drvideo,luo2025videorag,wang2026videoitg}; other approaches ground reasoning in frames or inspect clips on demand~\citep{ghazanfari2026cof,zhang2025dvd,yang2026longvt}. These advances improve evidence access, but reliable PCI assessment requires more than locating relevant behaviors. Evidence distributed across time and modalities must jointly satisfy participant, target, and temporal constraints. Retrieving a caregiver's prompt and a child's response, for example, does not establish that the response addresses that prompt within the required time window. Without assembling complementary observations and verifying these relations, a system risks crediting an interaction that does not satisfy the criterion~\citep{gandhi2022consistency}. 
A further challenge is determining when observations justify a negative judgment. Because cues may be missed in long videos, an unobserved response can reflect either a genuine lack of response or incomplete observation, risking false negative scores without explicit evidence sufficiency checks.
Reliable assessment therefore requires both joint verification of complementary evidence and an explicit distinction between insufficient observations and evidence that refutes a criterion.

To address these challenges, we propose EviChain, a framework that casts standardized criteria as executable queries over a shared interaction graph, coupling constrained evidence assembly with sufficiency-gated three-valued reasoning. Rather than treating video retrieval as top-$k$ clip selection, \model{} formulates evidence gathering as a constrained combinatorial assembly problem over a reusable multimodal interaction graph. Upstream multimodal observations are first organized once per video into a question-independent pool of candidate interaction chains, preserving local event provenance and amortizing perception across all assessment criteria. Offline, each standardized criterion is compiled into a validated Question Logic Program (QLP) that formalizes its required semantic roles, relational predicates, and applicability rules. At inference time, when no single chain satisfies all program roles, \model{} incrementally composes complementary chains into a compact evidence bundle by optimizing required-role coverage under explicit penalties for incompatible role reuse, participant or target mismatches, and temporal order violations.

To prevent missing observations from inducing false negative judgments, \model{} replaces standard binary evaluation with sufficiency-gated three-valued symbolic execution over truth values $\{\mathrm{T}, \mathrm{F}, \mathrm{U}\}$. Coupled with a criterion-specific structural sufficiency gate, symbolic execution yields a determinate support ($\mathrm{T}$) or refutation ($\mathrm{F}$) decision only when required roles and domain coverage constraints are verifiably satisfied; otherwise, missing primitive observations propagate as unresolved ($\mathrm{U}$). Rather than discarding symbolic structure when execution returns $\mathrm{U}$, \model{} routes the assembled evidence bundle, partial role bindings, and predicate-level failure trace to an evidence-conditioned video-language verifier. This selective routing transforms unconstrained long-video question answering into targeted disambiguation of specific unresolved predicates, while retaining an auditable execution trace for every prediction.

We summarize our contributions as follows:
\begin{itemize}
    \item We formulate criterion-guided evidence chain composition as a constrained assembly problem over a shared multimodal interaction graph. QLPs guide the selection and combination of complementary chains to maximize required-role coverage while penalizing participant, target, and temporal conflicts.

    \item We introduce sufficiency-aware symbolic reasoning that distinguishes incomplete observations from behavioral refutation through criterion-specific gates and three-valued execution, with failure-trace-guided verification reserved for unresolved cases.

    \item EviChain resolves 86.21\% of PCI-Bench assessments symbolically and surpasses all evaluated baselines in accuracy and Macro-F1 on both PCI-Bench and external IT-HOME evaluation, supporting generalization across datasets and assessment standards.
\end{itemize}

\section{Related Work}

\paragraph{Computational Parent-Child Interaction Analysis.}
Computational PCI research studies how observable behavior can support interaction assessment. HARMONI combines 3D reconstruction and audio processing to measure caregiver--child behavior in naturalistic videos~\citep{weng2025harmoni}. Other studies examine foundation models for autism-related behavioral observation~\citep{kommineni2025autism,feng2024genericllm_autism}. Closely related to our setting, \citet{shi2025jointattention} evaluated multimodal models on clinician-annotated PCI clips and identified difficulties with child-initiated eye contact and joint attention. These studies motivate richer behavioral representations and careful evaluation of perceptual capabilities. Our focus is on assembling such observations into evidence for standardized assessment criteria, whose decisions depend on participant roles, temporal contingencies, and complementary modalities.

\paragraph{Evidence-Grounded Long-Video Understanding.}
Video understanding methods address temporal localization and long-context processing through several complementary approaches. SeViLA, TimeChat, VTimeLLM, and LITA study relevant-frame selection or temporally grounded video-language modeling~\citep{yu2023sevila,ren2024timechat,huang2024vtimellm,huang2024lita}. LongVU compresses spatiotemporal representations, while VideoITG selects frames conditioned on instructions~\citep{shen2025longvu,wang2026videoitg}. Retrieval-based methods such as DrVideo and Video-RAG gather relevant textual or multimodal information~\citep{ma2025drvideo,luo2025videorag}; TRACE and VideoTree introduce structured event outputs and hierarchical video representations, respectively~\citep{guo2025trace,wang2025videotree}. More recent approaches make evidence acquisition part of inference: Deep Video Discovery and LongVT support iterative video inspection, while Chain-of-Frames grounds reasoning in cited frames~\citep{zhang2025dvd,yang2026longvt,ghazanfari2026cof}. These approaches provide mechanisms for locating and organizing relevant information~\citep{fan2024videoagentmemory}. We address the additional requirement of assembling observations that jointly satisfy an assessment criterion: a shared candidate chain pool supports criterion-guided composition, with explicit checks on role bindings, target identity, and temporal compatibility.

\paragraph{Executable Reasoning and Evidence Sufficiency.}
Program-aided and neuro-symbolic methods connect visual perception to executable reasoning~\citep{yi2020clevrer,gupta2023visprog}. ViperGPT composes perception APIs through generated Python programs~\citep{suris2023viper}, while NeuS-QA translates questions into temporal logic and checks them against a long-video automaton~\citep{shah2026neus}. These methods establish executable representations as an alternative to purely textual inference~\citep{pan2023logiclm}. Our emphasis is on criterion-guided evidence assembly: cached Question Logic Programs specify the roles and constraints used to retrieve, combine, and evaluate interaction chains. Related to the reject option studied in selective prediction~\citep{geifman2019selectivenet}, our symbolic stage retains an unknown state~\citep{bauer2011runtime} when observations do not justify a conclusion. Missing observations remain unresolved rather than becoming automatic refutations. Such cases are passed to an evidence-conditioned video-language verifier; the complete system resolves these cases into final binary predictions.

\begin{figure}[t]
    \centering
    \includegraphics[width=\linewidth]{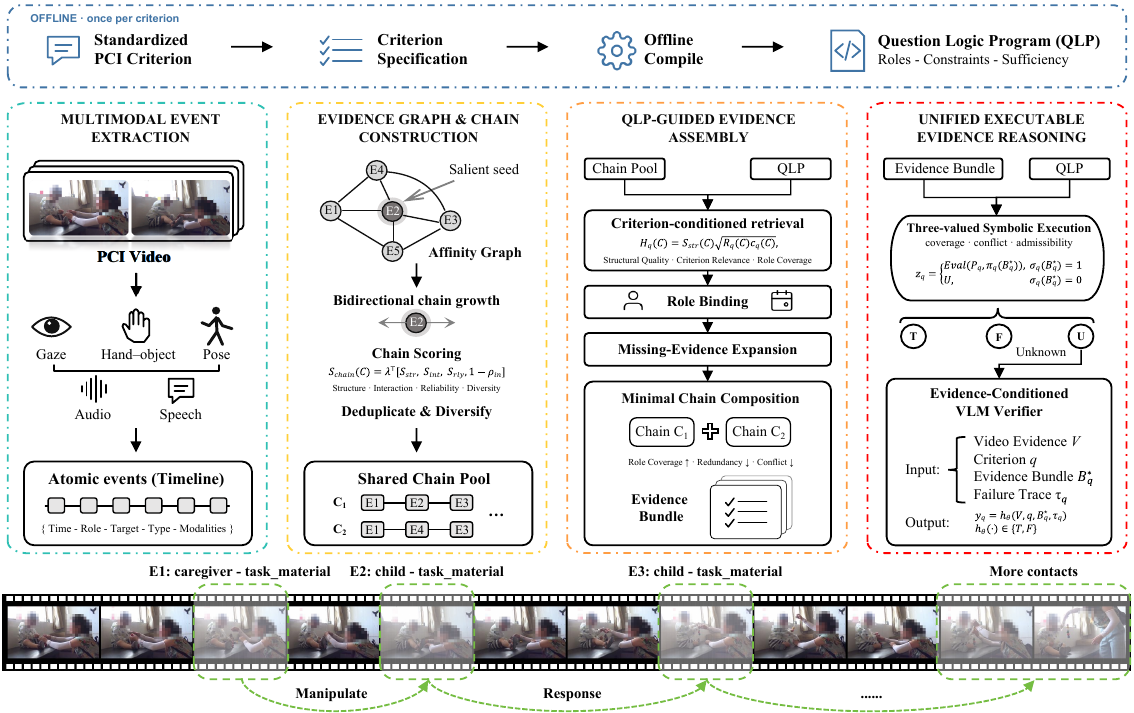}
    \caption{
    Overview of EviChain.
    Offline-compiled Question Logic Programs (QLPs) guide the retrieval and composition of reusable multimodal interaction chains.
    Sufficiency-aware three-valued execution resolves conclusive cases and routes unresolved cases to an evidence-conditioned video-language verifier.
    (See Appendix Figure~\ref{fig:pipeline_demo} for an end-to-end pipeline execution demonstration.)
    }
    \label{fig:framework}
\end{figure}

\section{Method}
\label{sec:method}

Given a video $V$ of duration $T_V$ and an assessment criterion $q$,
EviChain constructs a reusable representation of observable behavior
offline and turns the criterion into an executable evidence query.
We denote the validated Question Logic Program (QLP) by
$P_q=(\mathcal{R}_q,\Psi_q^{+},\Psi_q^{-},\Omega_q)$, where
$\mathcal{R}_q$ contains the semantic evidence roles,
$\Psi_q^{+}$ and $\Psi_q^{-}$ specify support and refutation conditions,
and $\Omega_q$ contains temporal, relational, and quantitative constraints.
The online computation factorizes as
\begin{equation}
V\xrightarrow{f_{\omega}}E_V
\xrightarrow{g}\mathcal{C}_V
\xrightarrow{a(\cdot,P_q)}B_q^{*}
\xrightarrow{d_{\theta}(\cdot,P_q)}\hat{y}_q.
\label{eq:method_factorization}
\end{equation}
Here $f_{\omega}$ is multimodal perception, $g$ induces a
question-independent candidate pool, $a$ retrieves and compactly
composes criterion-relevant evidence, and $d_{\theta}$ executes the
unified decision. Criterion authoring, prompting, program compilation,
and implementation details are provided in Appendix~B.

\subsection{Evidence Graph \& Chain Construction}
\paragraph{Question-Independent Multimodal Evidence Graph.}
\label{sec:evidence_graph}

Five modality-specific perceptors write to a shared temporal memory.
Every native output is normalized as an atomic observation
$e_i=(s_i,t_i,a_i,y_i,o_i,m_i,r_i)$, where
$0\leq s_i\leq t_i\leq T_V$ are its temporal boundaries;
$a_i,y_i,o_i$, and $m_i$ are the actor, event type, optional target,
and source modality; and $r_i\in[0,1]$ is calibrated reliability.
Categorical fields use finite vocabularies and each event retains a
source identifier. Consequently, the same event set $E_V$ can serve
every criterion without re-running perception or exposing item labels
to the perceptors.

We organize these observations into a sparse directed graph
$G_V=(E_V,A_V)$. An ordered pair $i<j$ is admissible only when it
satisfies the temporal gate and type-level transition rules.
The retained edge weight is
\begin{equation}
A_{ij}=\sqrt{r_i r_j}
\sum_{k\in\{\mathrm{tmp},\mathrm{act},\mathrm{tgt},\mathrm{rel},\mathrm{trn}\}}
\alpha_k\phi_k(i,j),
\qquad \alpha_k\geq 0,\quad \sum_k\alpha_k=1.
\label{eq:edge_affinity}
\end{equation}
Here $\phi_k(i,j)\in[0,1]$ measures temporal compatibility, actor
continuity, target continuity, explicit relation compatibility, or
behavioral transition compatibility.

Candidate discovery begins from salient observations rather than from
every node. Only high-salience events are retained as seeds.
Importantly, graph construction and seed selection depend on $V$
alone: neither receives $q$, a question identifier, a manual rule,
or a gold label. The temporal compatibility and salience definitions
are provided in Appendix~B.1.

\paragraph{Structural Candidate Chain Induction.}
\label{sec:chain_induction}

A candidate chain $C=(e_{i_1},\ldots,e_{i_\ell})$ is an ordered path
in $G_V$ representing one local interaction hypothesis. Starting from
each salient seed, the induction procedure alternates forward and
backward extensions. For an admissible event $v$, the marginal gain is
\begin{equation}
\Delta(v\mid C)
=\boldsymbol{\beta}^{\top}
[\ell(v,C),a(v,C),o(v,C),t(v,C),i(v,C)]
-\beta_{\mathrm{red}}\rho(v,C),
\label{eq:chain_growth}
\end{equation}
where the five bounded features measure the strongest retained edge,
actor and target continuity, temporal compatibility, and cross-actor
interaction; $\rho(v,C)\in[0,1]$ penalizes redundancy.
The best positive-gain event is added until the gain, step gap,
total duration, or chain length violates its bound.

Each completed chain is evaluated along four independent structural
axes: temporal continuity $T(C)$, relation consistency $L(C)$,
ordered dyadic transition quality $D(C)$, and generic interaction-role
coverage $E(C)$. The overall chain score is
\begin{equation}
S_{\mathrm{chain}}(C)
=\boldsymbol{\lambda}^{\top}
[S_{\mathrm{str}}(C),S_{\mathrm{int}}(C),S_{\mathrm{rly}}(C),
1-\rho_{\mathrm{in}}(C)].
\label{eq:chain_score}
\end{equation}
Here $S_{\mathrm{str}}(C)$ is the geometric mean of the applicable
structural axes; the remaining terms measure interaction strength,
event reliability, and within-chain diversity. All terms lie in
$[0,1]$, and $\boldsymbol{\lambda}$ is simplex-valued.
Exact definitions, aggregation weights, and implementation details
are provided in Appendix~B.2.

Nearby seeds often recover the same episode. We therefore collapse
chains whose combined node, temporal, event-type, and actor overlap
exceeds a duplicate threshold, and diversify the survivors with
maximal marginal relevance (MMR)~\citep{carbonell1998use}, using $S_{\mathrm{chain}}(C)$ as
relevance and $\operatorname{Sim}(C,C')$ as redundancy with trade-off
weight $\xi$. This retains strong alternatives at different times or
involving different participants and targets. The resulting pool
$\mathcal{C}_V=g(E_V)$ remains shared by all criteria.
The pool budget is $\lceil T_V/(0.7\,\mathrm{s})\rceil$ clipped to
$[80,250]$, where $T_V$ is video duration. This budget caps the shared
candidate pool; it is distinct from the query-specific bundle cap
$K_B$.

\begin{algorithm}[t]
\caption{EviChain Evidence Assembly and Execution}
\label{alg:evichain}
\begin{algorithmic}[1]
\Require Event graph $G_V$, candidate seeds $S_V$, criterion program $P_q$,
         bundle cap $K_B$
\Ensure Prediction $\hat{y}_q$ and auditable trace $\tau_q$
\State $\mathcal{C}_V\gets\varnothing$
\For{all seed $s\in S_V$}
    \State $C\gets\{s\}$; grow $C$ bidirectionally using
           $\Delta(v\mid C)$ until no legal extension remains
    \State Score $C$ by ~\eqref{eq:chain_score} and add $C$ to $\mathcal{C}_V$
\EndFor
\State Collapse near duplicates; diversify $\mathcal{C}_V$ by MMR
\State Rank legal chains with $H_q$ and select the top chain $C_1$
\State $B\gets\{C_1\}$; bind $B$ to $P_q$ and execute
\If{a required role is missing}
    \State Expand only compatible graph-local events; rebind and execute
\EndIf
\While{execution is insufficient or unresolved, and $|B|<K_B$}
    \State Add chain maximizing positive marginal gain minus redundancy
           and conflict; rebind
\EndWhile
\State $z_q,\tau_q\gets\operatorname{EER}(P_q,B)$
\If{$z_q=\mathrm{T}$}
    \State \Return Yes
\ElsIf{$z_q=\mathrm{F}$}
    \State \Return No
\Else
    \State \Return $h_{\theta}(V,q,B,\tau_q)$
\EndIf
\end{algorithmic}
\end{algorithm}

\subsection{QLP-Conditioned Evidence Assembly}
\label{sec:evidence_assembly}

Question dependence begins only after the candidate pool is frozen.
The QLP exposes event, actor, relation, temporal, target, and
semantic-role requirements. For each $C\in\mathcal{C}_V$, we form
a bounded match vector $\mathbf{m}(C,q)\in[0,1]^7$ from these typed
compatibilities and the two chain quality terms. Hard violations of
actor identity, direction, ownership, or time order are removed
before ranking. For a legal chain, relevance, bindable role coverage,
and the retrieval score are
\begin{equation}
\begin{aligned}
R_q(C)&=\boldsymbol{\eta}^{\top}\mathbf{m}(C,q),
\qquad c_q(C)=\frac{|\mathcal{R}^{\mathrm{bind}}_q(C)|}{|\mathcal{R}_q|},\\
H_q(C)&=S_{\mathrm{str}}(C)\sqrt{R_q(C)c_q(C)},
\end{aligned}
\label{eq:retrieval_score}
\end{equation}
where $\boldsymbol{\eta}$ is simplex-valued and
$\mathcal{R}^{\mathrm{bind}}_q(C)$ contains roles with at least one
legal event assignment. Let $\mathcal{C}_q$ denote the retrieved shortlist.

The top chain is bound first by enumerating type-compatible events
in temporal order and rejecting assignments that violate $\Omega_q$.
If only a brief or low-confidence role is missing, a bounded local
search examines existing graph neighbors. This expansion preserves
provenance: it may recover a previously unselected atomic event but
cannot synthesize one.

When a single chain is insufficient or leads to an unresolved
execution, the composer constructs a compact complementary bundle.
Let $B=\{C_1,\ldots,C_m\}\subseteq\mathcal{C}_q$ and
$E(B)=\bigcup_{i=1}^{m}E(C_i)$ denote the union of
provenance-preserving event identifiers in the selected chains.
The bundle score is
\begin{equation}
B_q^{*}=\operatorname*{arg\,max}_{B\subseteq\mathcal{C}_q,\,|B|\leq K_B}
\left[\operatorname{cov}_q(B)-\lambda_r\operatorname{red}(B)
-\lambda_c\operatorname{conf}_q(B)\right].
\label{eq:bundle_objective}
\end{equation}
Here $\lambda_r,\lambda_c\geq0$ are fixed penalty coefficients;
coverage, redundancy, and conflict are defined in Appendix~B.3.

\Eqref{eq:bundle_objective} is implemented greedily.
Starting from the highest-ranked chain, the composer adds the
candidate with the largest positive marginal score only when it
covers at least one previously unbound required role. Role binding,
conflict detection, and executable evaluation are repeated after
every addition. The formal procedure stops at sufficient and
conclusive execution, the bundle cap, or the absence of an
admissible positive-gain addition.

Joint execution across chains. Role-wise coverage is a retrieval surrogate: individually available role candidates need not admit a jointly consistent assignment. The event union is formed by identifier, so an observation shared
by two chains is counted once. For local chain-grounded predicates, role binding and symbolic evaluation operate on this pooled evidence:
\begin{equation}
\begin{aligned}
\pi_q(B)
&=\operatorname{Bind}\!\left(P_q,E(B)\right),
\qquad \pi_q(B)(r)\subseteq E(B),\quad r\in\mathcal{R}_q,\\
u_q^{\pm}(B)
&=\operatorname{Eval}_{\mathrm{AST}}\!\left(
\Psi_q^{\pm};\,\pi_q(B)\right)
\in\{\mathrm{T},\mathrm{F},\mathrm{U}\}.
\end{aligned}
\label{eq:joint_chain_execution}
\end{equation}
Here $\pi_q(B)(r)$ contains the event identifiers assigned to role
$r$ and is empty when that role remains unbound; $u_q^{+}(B)$
and $u_q^{-}(B)$ are the truth values of the support and refutation
conditions under the same binding. Different roles may therefore
be supplied by different chains, while their relations are evaluated
jointly. For example, an initiation in one chain and a response in
another must be evaluated together against the required temporal
relation. The item's full support or refutation condition, including
any quantifier and applicability rule, must still be evaluated before
a final symbolic label is accepted. Conflict and sufficiency checks
control acceptance of the resulting symbolic decision
(Section~\ref{sec:executable_reasoning}).

\subsection{Unified Executable Evidence Reasoning}
\label{sec:executable_reasoning}

Binding produces $\pi_q(B_q^{*})$, a mapping from program roles to
event identifiers. EviChain evaluates the bound QLP under three-valued
semantics, returning support ($\mathrm{T}$), refutation ($\mathrm{F}$),
or an unresolved result ($\mathrm{U}$).

A criterion-specific sufficiency condition
$\sigma_q(B_q^{*})\in\{0,1\}$ additionally checks whether the
assembled evidence permits a conclusive decision. It evaluates
required-role coverage, binding admissibility, and evidence conflicts.
The symbolic outcome is
\begin{equation}
z_q=
\begin{cases}
\operatorname{Eval}\!\left(P_q,\pi_q(B_q^{*})\right),
    & \sigma_q(B_q^{*})=1,\\
\mathrm{U}, & \sigma_q(B_q^{*})=0.
\end{cases}
\label{eq:symbolic_outcome}
\end{equation}

Under strong Kleene semantics (Kleene, 1952), missing primitive
observations remain unresolved rather than becoming refutations.
Conjunction, disjunction, quantification, temporal ordering, counting,
duration, and ratio predicates propagate the three truth values
according to their corresponding execution rules.

The complete EviChain decision follows a single conditional rule:
$\hat{y}_q=z_q$ whenever $z_q\in\{\mathrm{T},\mathrm{F}\}$;
otherwise, $\hat{y}_q=h_{\theta}(V,q,B_q^{*},\tau_q)$, where
$\tau_q$ denotes the predicate-level failure trace.
Thus, $h_{\theta}$ operates strictly as a conditional fallback branch: it remains inactive whenever symbolic execution is conclusive and is invoked only on unresolved cases using the same criterion, selected bundle, role bindings, and failure trace.
Direct Video+Question inference is retained only as an ablation. For every prediction, EviChain stores the selected event identifiers, bundle scores, $z_q$, $\tau_q$, and the final decision source.

\section{Experiments}
\label{sec:experiments}

\subsection{Experimental Setup}
\label{subsec:setup}

\paragraph{PCI-Bench.}
We introduce PCI-Bench using parent--child interaction recordings from a multicenter study. The evaluation set contains 243 video sessions, each annotated for all 73 criteria of the NCAST Parent--Child Interaction Teaching Scale, yielding 17,739 binary video--criterion assessments. Labels were determined through voting by multiple domain experts and underwent an additional verification step before finalization. A separate set of 10 videos is used for method development and is excluded from evaluation. The criteria concern observable caregiver and child behaviors, including temporal responses and interactions with task materials. Dataset composition and duration statistics are provided in Appendix~\ref{app:dataset_overview}.

\paragraph{IT-HOME.}
For external evaluation, we use data from \citet{xu2024psychometric}, a study of parent--child interaction assessment that incorporates the Infant--Toddler Home Observation for Measurement of the Environment (IT-HOME), a 45-item inventory of the caregiving environment. We select 30 videos from this study and evaluate 14 observational items assessable from the recordings, yielding 420 binary assessments. This evaluation extends beyond PCI-Bench to a different assessment instrument.

\paragraph{Baselines and evaluation.}
We compare against ten baselines spanning frame selection, temporal reasoning, audio-visual reasoning, and general video-language understanding.  All baselines are evaluated using publicly released official checkpoints and their recommended preprocessing and inference configurations. We use the same evaluation split and binary-answer protocol across methods while preserving each model's native input interface. Table~\ref{tab:main_results} reports main comparisons on both datasets; ablations are conducted on PCI-Bench. For \model{}, the candidate pool is shared across criteria, and the conditional verifier is invoked only after an unknown symbolic result.

\subsection{Main Results}
\label{subsec:main_results}
% Requires \usepackage{booktabs}

\begin{table*}[t]
\centering
\caption{
Comparison on PCI-Bench and IT-HOME (\%).
V and A+V denote visual-only and audio-visual inputs.
Bold and underline indicate the best and second-best
results in each column, respectively.
}
\label{tab:main_results}
\small
\renewcommand{\arraystretch}{1.10}
\begin{tabular}{lcrrrr}
\toprule
& & \multicolumn{2}{c}{PCI-Bench}
  & \multicolumn{2}{c}{IT-HOME} \\
\cmidrule(lr){3-4}
\cmidrule(lr){5-6}
Method & Input
& Acc.$\uparrow$ & Macro-F1$\uparrow$
& Acc.$\uparrow$ & Macro-F1$\uparrow$ \\
\midrule

\multicolumn{6}{l}{
    \textit{Video understanding and reasoning methods}
} \\

SeViLA~\citep{yu2023sevila}
& V
& 37.32 & 28.63
& 55.71 & 50.18 \\

VideoITG-8B~\citep{wang2026videoitg}
& V
& 62.60 & 57.41
& 45.71 & 42.98 \\

CoF~\citep{ghazanfari2026cof}
& V
& 44.42 & 41.61
& 32.62 & 32.48 \\

LongVT-RL~\citep{yang2026longvt}
& V
& 40.50 & 34.48
& 21.90 & 19.80 \\

SASR~\citep{yang2024sasr}
& A+V
& 64.55 & 42.33
& 62.62 & 56.18 \\

TSPM~\citep{li2024boosting}
& A+V
& \underline{67.50} & 54.39
& 45.00 & 42.03 \\

\midrule
\multicolumn{6}{l}{
    \textit{General-purpose multimodal language models}
} \\

Qwen2.5-VL-7B~\citep{bai2025qwen25vl}
& V
& 58.72 & 58.13
& 55.24 & 51.54 \\

LLaVA-OneVision-7B~\citep{li2025llavaonevision}
& V
& 60.63 & 54.94
& 56.19 & 52.30 \\

VideoLLaMA2.1-7B~\citep{cheng2024videollama2}
& A+V
& 65.87 & 55.08
& \underline{68.33} & 46.86 \\

Qwen2.5-Omni-7B~\citep{xu2025qwen25omni}
& A+V
& 63.15 & \underline{59.23}
& 66.43 & \underline{58.35} \\

\midrule
\textbf{EviChain (Ours)}
& A+V
& \textbf{69.90} & \textbf{63.75}
& \textbf{79.76} & \textbf{67.34} \\

\bottomrule
\end{tabular}
\end{table*}

\paragraph{Main evaluation on PCI-Bench.}
Table~\ref{tab:main_results} shows that \model{} achieves the highest accuracy and Macro-F1 on PCI-Bench, reaching 69.90\% and 63.75\%, respectively. It outperforms TSPM, the strongest baseline in accuracy, by 2.40 percentage points, and Qwen2.5-Omni, the strongest baseline in Macro-F1, by 4.52 points. The differing baseline results highlight the importance of class-balanced evaluation: TSPM achieves 67.50\% accuracy but only 54.39\% Macro-F1, whereas Qwen2.5-Omni attains 59.23\% Macro-F1 despite its lower accuracy. In contrast, \model{} improves both metrics, demonstrating consistent gains in overall and class-balanced performance.

This gap reflects the structural demands of PCI-Bench, where 50 of the 73 criteria require verifying temporal contingencies, directed responses, or behavioral absence rather than isolated actions (Table~\ref{tab:criterion_structure}). Consequently, stratifying performance by evidence requirement (Appendix~\ref{app:performance_by_evidence}, Table~\ref{tab:performance_by_evidence}) shows that \model{} surpasses TSPM across all three groups, with the largest gains on global coverage and exclusion criteria ($+6.61$ points in accuracy and $+16.51$ points in Macro-F1). Notably, symbolic execution alone resolves 86.21\% of all assessments, leaving only 13.79\% of unresolved cases to the conditional verifier (Table~\ref{tab:stage_decomposition}).

\paragraph{External evaluation on IT-HOME.}
On IT-HOME, \model{} achieves 79.76\% accuracy and 67.34\% Macro-F1, outperforming the strongest baseline for each metric by 11.43 and 8.99 percentage points, respectively (Table~\ref{tab:main_results}). Baseline rankings change across datasets: TSPM leads in accuracy on PCI-Bench, whereas VideoLLaMA2.1 performs best on IT-HOME; \model{} ranks first on both metrics in both evaluations. 
The gains on IT-HOME suggest that the framework is not tied to the specific criteria of PCI-Bench, but can also handle observational requirements defined by a different assessment instrument.
% These results provide evidence that the framework's utility extends beyond the PCI criteria to a different assessment instrument, supporting criterion-guided evidence composition and reasoning as an approach to assessing diverse caregiver--child behaviors.

\subsection{Effect of Perceptual Modalities}
\label{subsec:ablations}

\begin{table}[t]
\centering\small
\caption{
Perceptual evidence ablation on PCI-Bench (\%).
Cov.: symbolic coverage; 
Ans. Acc.: accuracy on determinate symbolic outputs.
The remaining metrics evaluate final outputs.
Audio removal excludes acoustic events and speech transcripts;
transcript removal retains acoustic events.
}
\label{tab:ablation_modality}
\renewcommand{\arraystretch}{1.10}
\begin{tabular}{llrrr}
\toprule
& \multicolumn{2}{c}{Symbolic stage} & \multicolumn{2}{c}{Complete pipeline}\\
\cmidrule(lr){2-3}\cmidrule(lr){4-5}
Configuration & Cov. & Ans. Acc. & Acc. & Macro-F1\\
\midrule
All modalities & 86.21 & 69.72 & 69.90 & 63.75\\
w/o audio evidence & 70.37 & 70.07 & 66.22 & 55.42\\
w/o speech transcripts & 77.25 & 71.15 & 67.52 & 57.48\\
w/o hand--object interactions & 85.02 & 68.29 & 66.78 & 57.34\\
w/o gaze & 85.43 & 68.69 & 67.52 & 59.79\\
w/o body movements & 86.24 & 69.36 & 67.93 & 60.01\\
\bottomrule
\end{tabular}
\end{table}
\paragraph{Perceptual inputs.}
Table~\ref{tab:ablation_modality} separates the effects of perceptual evidence on symbolic coverage and final prediction quality. Removing acoustic and speech evidence causes the largest drops in coverage and Macro-F1 (15.84 and 8.33 percentage points), while removing speech transcripts alone reduces them by 8.96 and 6.27 points, respectively, highlighting the contribution of linguistic content. Among visual sources, hand--object interactions have the largest Macro-F1 impact (6.41 points), despite reducing coverage by only 1.19 points. Removing body movements even slightly increases coverage while lowering Macro-F1, showing that more determinate decisions do not necessarily imply better predictions. These results indicate that perceptual evidence supports both symbolic decision availability and recognition of unsatisfied criteria.

% \begin{table}[t]
% \centering
% \caption{Evidence assembly ablation (\%).
% $\overline{n}_{\mathrm{chain}}$ is the mean chain count; Cov. and Ans. Acc.
% are symbolic coverage and accuracy on determinate outputs.
% All variants use the same perception.}
% \label{tab:ablation_assembly}
% \small
% \setlength{\tabcolsep}{3pt}
% \renewcommand{\arraystretch}{1.10}
% \begin{tabular*}{\linewidth}{@{\extracolsep{\fill}}llrrrrr@{}}
% \toprule
% & & & \multicolumn{2}{c}{Symbolic stage} & \multicolumn{2}{c}{Final prediction} \\
% \cmidrule(lr){4-5}\cmidrule(l){6-7}
% ID & Assembly strategy & $\overline{n}_{\mathrm{chain}}$
% & Cov. & Ans. Acc. & Acc. & Macro-F1 \\
% \midrule
% A & Top-1 retrieval          & 0.94 & 28.11 & 74.17 & 60.19 & 59.29 \\
% C & Top-3 union              & 2.80 & 30.63 & \textbf{74.78} & 61.32 & 60.25 \\
% B & Local role expansion    & 3.64 & \textbf{86.77} & 66.59 & 66.05 & 54.01 \\
% D & QLP composition w/o conflict control
%                             & 1.76 & 86.21 & 69.72 & 68.67 & 60.89 \\
% E & Full QLP composition    & 1.75 & 86.21 & 69.72 & \textbf{69.90} & \textbf{63.75} \\
% \bottomrule
% \end{tabular*}
% \end{table}

% Requires \usepackage{booktabs}

\begin{table}[t]
\centering
% \caption{Evidence construction and composition ablation (\%).
% All variants share the same perceptual observations and QLPs.
% Panel (a) varies candidate construction with downstream processing
% fixed; panel (b) varies evidence assembly with the candidate pool fixed.
% Cov. and Ans. Acc. denote symbolic coverage and accuracy on
% determinate outputs.}
\caption{Evidence construction and composition ablation on PCI-Bench (\%). All variants use the same fixed perceptual observations and criterion-specific QLPs. Panel (a) varies candidate construction with downstream processing fixed; panel (b) varies evidence assembly with the candidate pool fixed. Cov. and Ans. Acc. denote symbolic coverage and accuracy on determinate symbolic outputs.}
\label{tab:ablation_evidence}
\small
\renewcommand{\arraystretch}{1.10}
\begin{tabular}{lrrrr}
\toprule
& \multicolumn{2}{c}{Symbolic stage}
& \multicolumn{2}{c}{Complete pipeline} \\
\cmidrule(lr){2-3}
\cmidrule(lr){4-5}
Configuration
& Cov. & Ans. Acc. & Acc. & Macro-F1 \\
\midrule

\multicolumn{5}{l}{\textit{(a) Candidate-chain construction}} \\
Temporal-neighbor chains
& 86.68 & 69.52 & 67.18 & 61.25 \\
w/o structural chain-score term
& 86.30 & 69.61 & 67.12 & 61.09 \\
w/o deduplication and MMR
& 85.81 & 69.76 & 67.07 & 61.13 \\
Temporal-only graph affinity
& 85.95 & 69.21 & 66.69 & 60.45 \\

\midrule
\multicolumn{5}{l}{\textit{(b) Criterion-guided evidence assembly}} \\
Top-1 retrieval
& 28.11 & 74.17 & 60.19 & 59.29 \\
Top-3 union
& 30.63 & 74.78 & 61.32 & 60.25 \\
Local role expansion
& 86.77 & 66.59 & 66.05 & 54.01 \\
QLP composition w/o conflict control
& 86.21 & 69.72 & 68.67 & 60.89 \\

\midrule
Full EviChain
& 86.21 & 69.72 & 69.90 & 63.75 \\
\bottomrule
\end{tabular}
\end{table}
\subsection{Evidence Construction and Composition}
\label{sec:evidence_analysis}

\paragraph{Evidence structure matters beyond symbolic coverage.}
Table~\ref{tab:ablation_evidence}(a) distinguishes making a criterion decidable from constructing evidence that supports reliable assessment. Across candidate-construction ablations, symbolic coverage remains within 85.81--86.68\% and answered accuracy within 69.21--69.76\%, yet final accuracy and Macro-F1 decrease by 2.72--3.21 and 2.50--3.30 percentage points, respectively. Temporal-only graph affinity yields the largest decline, while removing structural scoring or candidate diversification also reduces both final metrics. Temporal proximity thus provides a useful starting point, but does not recover the benefit of relationally organized candidates. The contrast between stable aggregate symbolic metrics and lower final performance indicates that candidate structure matters beyond coverage, affecting the evidence available to the combined decision and verification process.

\paragraph{Criterion-Guided Evidence Composition.}
Table~\ref{tab:ablation_evidence}(b) tests the premise of QLP-guided composition: individually relevant chains need not jointly satisfy a criterion. Expanding Top-1 retrieval to a Top-3 union raises symbolic coverage only from 28.11\% to 30.63\%, whereas full composition reaches 86.21\% and improves final accuracy over Top-3 by 8.58 points. The higher answered accuracy of retrieval-only variants applies to a much smaller decision subset. Local role expansion reaches 86.77\% coverage, but underperforms full composition in answered accuracy (66.59\% vs.\ 69.72\%) and final Macro-F1 (54.01\% vs.\ 63.75\%). Filling required roles therefore makes more criteria decidable without ensuring that the selected evidence supports reliable joint evaluation. Conflict control hardly changes the overall symbol indicators, but it can improve the final accuracy, which suggests that a more reasonable combination of evidence helps with downstream VLM verification. These comparisons support criterion-constrained composition: complementary role coverage and joint relational compatibility are both important to assembling useful evidence.

\begin{table}[t]
\centering
% \caption{Evidence reasoning and decision-policy ablation (\%). All results cover 17,739 pairs. VLM scope specifies which pairs receive a final VLM decision; The all-pair AST variant(Chain evidence with AST execution) uses the same evidence package and verifier configuration as full EviChain, but delegates all final decisions to the VLM. Binary execution disables the sufficiency gate and treats missing primitive evidence as false. The last three rows share the same three-valued symbolic stage and differ only in the handling of unresolved cases.}
\caption{Evidence reasoning and decision-policy ablation on 17,739 pairs (\%). VLM scope indicates which pairs receive final VLM decisions. ``Chain evidence with AST execution'' shares the full method's evidence package and verifier configuration, but sends all pairs to the VLM. Binary execution disables the sufficiency gate and treats missing primitive evidence as false. The last three rows retain identical symbolic predictions and differ only in resolving unknown cases.}
\label{tab:ablation_decision}
\small
\renewcommand{\arraystretch}{1.10}
\begin{tabular}{lllrr}
\toprule
Configuration & VLM / fallback & VLM scope
& Acc. & Macro-F1 \\
\midrule
\multicolumn{5}{l}{
\textit{(a) Evidence-conditioned VLM reasoning}} \\
Direct video reasoning
& Qwen2.5-VL & All pairs & 58.72 & 58.13 \\
Chain evidence without execution
& Qwen2.5-VL & All pairs & 63.26 & 43.28 \\
Chain evidence with AST execution
& Qwen2.5-VL & All pairs & 64.49 & 62.09 \\
\midrule
\multicolumn{5}{l}{
\textit{(b) Symbolic decision and conditional verification}} \\
Closed-world binary execution
& None & None & 64.61 & 63.73 \\
Three-valued execution, default No
& Unknown to No & None & 66.05 & 62.02 \\
EviChain with Omni verification
& Qwen2.5-Omni & Unknown only & 67.87 & 59.13 \\
\midrule
Full EviChain
& Qwen2.5-VL & Unknown only
& 69.90 & 63.75 \\
\bottomrule
\end{tabular}
\end{table}
\subsection{Sufficiency-Aware Reasoning and Verification}
\label{sec:reasoning_analysis}

\paragraph{Symbolic execution contributes beyond VLM conditioning.}
Table~\ref{tab:ablation_decision}(a) separates the value of behavioral evidence from that of executing criterion-specific constraints. With the same Qwen2.5-VL backbone, chain evidence before execution improves accuracy over direct video reasoning but reduces Macro-F1, showing that relevant observations alone do not ensure reliable criterion-level judgments. Incorporating AST execution achieves 64.49\% accuracy and 62.09\% Macro-F1, improving both metrics over direct inference. The controlled verifier-input study in Appendix Table~\ref{tab:verifier_inputs_detailed} also shows gains from adding AST traces on the fixed unknown subset, supporting their role in exposing unresolved predicates to the verifier. Nevertheless, asking the execution-informed VLM to make every final decision still trails \model{} by 5.41 points in accuracy and 1.66 points in Macro-F1. The benefit therefore extends beyond richer VLM context: \model{} retains accepted symbolic conclusions and reserves verification for unresolved assessments, achieving higher performance with final VLM decisions on only 13.79\% of pairs.

\paragraph{Separating insufficient evidence from negative decisions.}
Table~\ref{tab:ablation_decision}(b) contrasts binary execution, default negative assignment, and conditional verification. Disabling the sufficiency gate and using closed-world binary execution yields 64.61\% accuracy and 63.73\% Macro-F1. Retaining three-valued execution and the gate but mapping unknown outcomes to No raises accuracy to 66.05\% while lowering Macro-F1 to 62.02\%. Preserving uncertainty during execution is therefore insufficient when unresolved cases ultimately receive a default negative label. Keeping conclusive symbolic predictions fixed and verifying unknown cases instead improves accuracy and Macro-F1 by 3.85 and 1.73 points, respectively. The complete policy exceeds binary execution by 5.29 points in accuracy while maintaining comparable Macro-F1 (63.75\% vs.\ 63.73\%). Replacing Qwen2.5-VL with Qwen2.5-Omni provides no improvement despite additional raw audio, suggesting limited benefit from direct audio access beyond the audio-derived evidence in this comparison. These results demonstrate the value of coupling sufficiency-aware execution with evidence and failure-trace-conditioned verification: accepted symbolic conclusions determine answers, while unresolved evidence receives further assessment.

\section{Conclusion}

We introduced \model{}, a framework that treats criterion-guided video assessment as constrained evidence composition and sufficiency-aware reasoning. Its central premise is that relevant observations must jointly satisfy a criterion's relational requirements, while missing observations should remain distinct from evidence of behavioral absence. QLP-guided composition makes these requirements explicit during evidence assembly, and three-valued execution preserves unresolved judgments for failure-trace-guided verification. We also introduced PCI-Bench and demonstrated gains over all evaluated baselines on both PCI-Bench and an external IT-HOME evaluation set. Ablations further highlight the importance of relationally compatible evidence and selective verification in criterion-level assessment.

More broadly, our work highlights a distinction between detecting relevant behaviors and establishing whether they satisfy a standardized assessment criterion. In parent--child interaction assessment, a criterion defines not only what behaviors to observe, but also how observations must relate and what evidence is needed to justify a decision. By making these requirements executable, \model{} connects reusable video-level observations with criterion-specific evidence assembly and reasoning. This provides a structured approach to behavioral video assessment in which decisions are grounded in explicit evidence and the conditions under which that evidence supports a conclusion.

\subsection*{AI Use Statement}
Generative AI tools were used to assist with language editing, drafting and restructuring portions of the manuscript, literature discovery, and feedback on the presentation of the methodology and experimental analysis. AI-assisted literature suggestions were manually verified against the original sources, and all AI-assisted text, technical descriptions, experimental interpretations, and citations were reviewed and revised by the authors. Generative AI tools were not used to generate synthetic datasets or to prove mathematical claims.

\subsection*{Ethics Statement}
The recordings used in PCI-Bench were collected as part of a multicenter mother--child interaction study approved by the Ethics Committee of the Capital Institute of Pediatrics (Approval No.~SHERLL2018009).

\subsection*{Reproducibility statement}
We plan to release the code on GitHub. Additional implementation details are provided in the appendix. Due to privacy restrictions on the parent--child interaction recordings, PCI-Bench is not publicly available for download. Researchers interested in reproducing the reported results may contact the authors to inquire about data access, which is subject to applicable privacy restrictions.

\bibliography{iclr2027_conference}
\bibliographystyle{iclr2027_conference}

% Entry file: load this file, appendix_logic.tex, then appendix_experiments.tex.
% Required packages: amsmath, amssymb, booktabs, tabularx, array, placeins.
% Author-only checks and main-text edits are listed in REVISION_NOTES.md.
\clearpage

\appendix
\setcounter{table}{0}
\renewcommand{\thetable}{A\arabic{table}}

\setcounter{figure}{0}
\renewcommand{\thefigure}{A\arabic{figure}}

\setcounter{equation}{0}
\renewcommand{\theequation}{A\arabic{equation}}

\begin{figure*}[t]
    \centering
    \includegraphics[width=\textwidth]{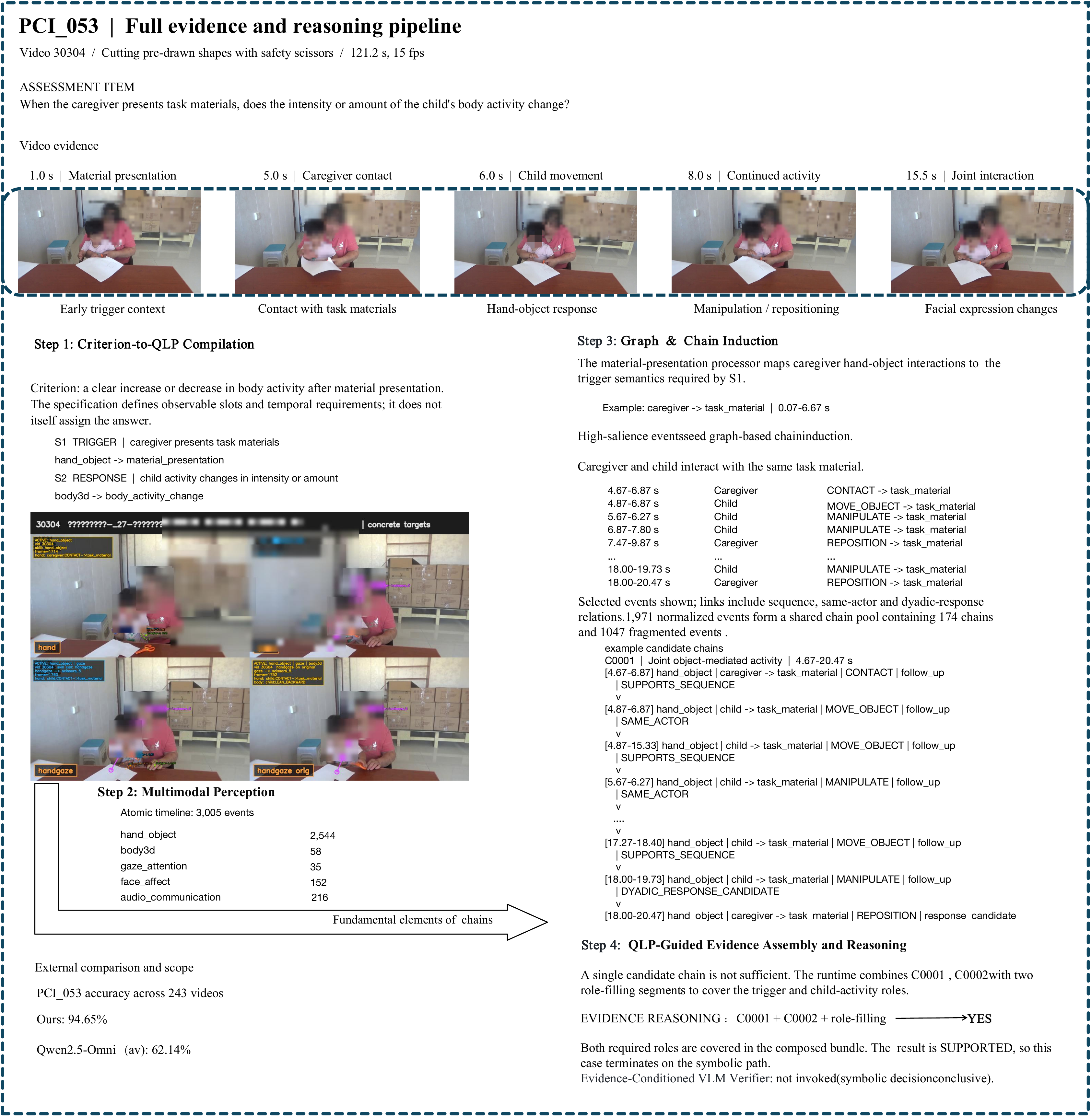}
    \caption{\textbf{Full-pipeline execution workflow of EviChain.} The figure traces atomic multimodal event extraction, QLP-guided evidence composition, and conclusive symbolic termination on a benchmark instance.}
    \label{fig:pipeline_demo}
\end{figure*}

\section{Benchmark and Evaluation Protocol}
\label{app:benchmark}

\subsection{PCI Dataset Composition and Development Split}
\label{app:dataset_overview}
The source annotation table contains 255 sessions. We exclude two sessions with incomplete criterion labels and reserve 10 sessions for development, leaving 243 evaluation videos. Each evaluation video has binary reference labels for all 73 criteria, giving 17,739 video--criterion pairs: 11,253 positive and 6,486 negative labels. The development videos and their families are disjoint from the evaluation set.

Table~\ref{tab:pci_dataset_overview} summarizes the evaluation recordings. The 15 instructional tasks describe the activity performed in a session; they are distinct from the 73 assessment criteria applied to every session. Bead threading accounts for 44.4\% of the videos, and most recordings last between one and three minutes. These distributions reflect the natural composition of the collected sessions across instructional tasks and recording durations.
% AUTHOR CHECK: confirm family-level separation against the actual split manifest.
% Add annotation provenance and quality-control facts once supplied; none are inferred here.

\begin{table}[htbp]
\centering\small
\caption{PCI-Bench evaluation set. All statistics exclude the 10 development videos. Every evaluation video is assessed against all 73 criteria.}
\label{tab:pci_dataset_overview}
\begin{tabular}{lr}
\toprule
\multicolumn{2}{l}{\textit{Evaluation size and labels}}\\
\midrule
Video sessions & 243\\
Criteria per video & 73\\
Video--criterion pairs & 17,739\\
Positive / negative labels & 11,253 / 6,486\\
\midrule
\multicolumn{2}{l}{\textit{Video duration}}\\
\midrule
Total duration & 10.34 h\\
Mean $\pm$ standard deviation & $153.2\pm103.8$ s\\
Median [Q1, Q3] & $126.9\ [84.5,196.8]$ s\\
Minimum / maximum & $19.7 / 722.8$ s\\
$\leq1$ min & 31 (12.8\%)\\
$>1$--$3$ min & 143 (58.8\%)\\
$>3$--$5$ min & 45 (18.5\%)\\
$>5$ min & 24 (9.9\%)\\
\midrule
\multicolumn{2}{l}{\textit{Recorded instructional task}}\\
\midrule
Bead threading & 108 (44.4\%)\\
Copying a straight line with a crayon & 34 (14.0\%)\\
Completing a three-piece puzzle & 26 (10.7\%)\\
Stacking blocks & 20 (8.2\%)\\
Other 11 tasks & 55 (22.6\%)\\
\bottomrule
\end{tabular}
\end{table}

\subsection{Criterion Structure and Representative Examples}
\label{app:criterion-groups}
The criteria are organized into three mutually exclusive and exhaustive groups describing their evidence requirements (Table~\ref{tab:criterion_examples}): atomic evidence (C1), compositional and temporal reasoning (C2), and global coverage and exclusion (C3). This grouping reflects the primary behavioral and structural constraints required to verify each criterion. Fifty of the 73 criteria belong to Groups C2 and C3, extending beyond atomic event or state recognition to require joint verification of temporal contingencies, multi-actor coordination, or session-wide behavioral patterns.

Only representative paraphrases are shown because the full scale wording is subject to copyright restrictions. The examples identify the relevant actors and conditions without reproducing the complete 73-item instrument. These descriptive groups characterize the assessment evidence requirements and are distinct from the executable logic families used by the sufficiency checker in Appendix~\ref{app:logic}.

\begin{table}[htbp]
\centering\small
\caption{Criterion structure groups and representative paraphrases. Counts sum to 73; the item identifier in parentheses refers to the original scale.}
\label{tab:criterion_examples}
\label{tab:criterion_structure}
\begin{tabularx}{\linewidth}{cl r >{\raggedright\arraybackslash}X}
\toprule
Group & Evidence requirement & Items & Representative condition\\
\midrule
C1 & Atomic evidence & 23 & (25) The caregiver smiles or laughs at the child during teaching.\\
C2 & Compositional and temporal reasoning & 34 & (64) The child vocalizes or babbles within 5 seconds after the caregiver speaks.\\
C3 & Global coverage and exclusion & 16 & (11) The caregiver avoids physically forcing the child to complete the task.\\
\bottomrule
\end{tabularx}
\end{table}

\subsection{Evaluation Units and Metric Interpretation}
\label{app:metrics}
% Complete-pipeline metrics pool predictions over the 17,739 video--criterion pairs. Accuracy is the fraction of correct binary predictions. Macro-precision, macro-recall, and Macro-F1 are the unweighted averages of the corresponding positive- and negative-class metrics. Thus, Macro-F1 averages the two class-specific F1 scores; it is neither the harmonic mean of macro-precision and macro-recall nor an average of 73 separately computed criterion scores.
Complete-pipeline metrics pool predictions over all 17,739 video-criterion pairs. Accuracy is the fraction of correct binary predictions, while macro-precision, macro-recall, and Macro-F1 are the unweighted averages of the positive- and negative-class metrics.

For symbolic execution, let $N$ be the total number of pairs, $N_{\rm det}$ the number with determinate outputs, and $N_{\rm correct}$ the number of correct determinate outputs. Coverage is $N_{\rm det}/N$, answered accuracy is $N_{\rm correct}/N_{\rm det}$, and symbolic end-to-end accuracy is $N_{\rm correct}/N$, counting unresolved cases as incorrect. Symbolic end-to-end accuracy therefore equals coverage times answered accuracy when both are expressed as fractions. The complete pipeline instead evaluates the final binary predictions after conditional verification. All methods answer the same binary assessment task under each model's native input interface, reflecting an end-to-end system-level comparison.

\FloatBarrier

\subsection{IT-HOME External Evaluation}
\label{app:it_home}

\paragraph{Source and assessment scope.}
The Infant--Toddler Home Observation for Measurement of the Environment (IT-HOME) inventory assesses the quality of the caregiving environment through 45 binary items spanning responsivity, acceptance, organization, learning materials, involvement, and variety. Our external evaluation uses recordings and corresponding item-level labels from the study of \citet{xu2024psychometric}, which examined parent--child interaction assessment in an urban Chinese population and incorporated IT-HOME. The recordings and labels were provided by the study authors. We select 30 videos and evaluate a subset of items assessable from the available recordings.

\paragraph{Item selection.}
The supplied instrument distinguishes observational items from those requiring caregiver interviews or allowing either source of information. Our evaluation retains 14 of the 17 items designated as observational, excluding items 6, 11, and 16 on the advice of the developers of IT-HOME. They cover caregiver responsiveness, acceptance, environmental safety, and supervision. This subset defines a recording-based assessment task; it does not reproduce the complete 45-item inventory or estimate its total score.

\paragraph{Evaluation protocol.}
Each of the 30 videos is evaluated against all 14 selected items, yielding 420 binary video--item assessments with 324 YES and 96 NO reference labels. All methods are evaluated on the same assessment pairs. Accuracy is computed over all 420 predictions, and Macro-F1 is the unweighted average of the YES- and NO-class F1 scores, following the metric definition used for PCI-Bench.

\paragraph{Parameter transfer and criterion-specific QLPs.}
We reuse the graph-construction weights, retrieval parameters, and family-conditioned sufficiency thresholds selected on the PCI-Bench development set without retuning them on IT-HOME. QLPs are generated anew from the IT-HOME questions and assessment criteria using the same compilation procedure. Reference labels are not provided during QLP generation. They are used only to compute evaluation metrics, not to tune parameters, revise QLPs, or select evaluation videos or items.

% \paragraph{Parameter transfer and label separation.}
% We reuse the graph-construction weights, retrieval parameters, and family-conditioned sufficiency thresholds selected on the PCI-Bench development set without retuning them on IT-HOME. IT-HOME reference labels are used only to compute evaluation metrics, not to tune parameters, revise QLPs, or select evaluation videos or items.

% \paragraph{Criterion specification and QLP construction.}
% The IT-HOME item specifications are grounded in the supplied  HOME administration guide HOME, which provides item-level definitions, administration and scoring instructions, and the designated sources of assessment information (observation, interview, or either). For the 14 selected observational items, these rubric descriptions provide the specification for QLP compilation and predicate grounding. The guide supplies assessment rules rather than video-specific answers; QLP construction does not use the reference labels of the evaluation recordings.QLPs are generated using the offline compilation procedure described in Appendix B.5 and checked against the guide by Professionals.
\section{Implementation and Executable Reasoning}
\label{app:implementation}

\subsection{Development Procedure and Candidate Construction}
\label{app:dev-selection}
\label{app:graph-details}
\label{app:growth-details}
We use a separate set of 10 videos for method development and parameter selection, excluding all evaluation videos. Method-specific weights, thresholds, search budgets, and stopping criteria are selected on this development set and frozen before evaluation. Most parameters are manually selected, while family-conditioned sufficiency thresholds are determined by grid search on the same set. No task-specific gradient-based training, fine-tuning, or reinforcement learning is performed. Behavioral constraints prescribed by individual criteria, such as response time windows, are encoded in their QLPs rather than tuned as model hyperparameters.

Temporal compatibility and seed salience.
We define the temporal gap between observations $i$ and $j$ as
$\delta_{ij}=\max(0,s_j-t_i)$ and compute their temporal
compatibility as $\phi_{\mathrm{tmp}}(i,j)=\exp(-\delta_{ij}/\tau)$,
where $\tau>0$ controls the rate of decay with increasing temporal
separation. Actor continuity, target continuity, explicit relation
compatibility, and behavioral transition compatibility provide four
additional terms $\phi_k(i,j)\in[0,1]$.
The resulting edge weight satisfies
$0\leq A_{ij}\leq\sqrt{r_i r_j}\leq1$.
This reliability-dependent upper bound limits the weight assigned
to connections involving low-confidence observations, even when
their structural compatibility is high.

We rank $e_i$ by the weighted combination
$\operatorname{sal}(e_i)=\boldsymbol{\gamma}^{\top}
[r_i,\widetilde d_i,x_i,\nu_i]$, where
$\widetilde d_i,x_i$, and $\nu_i$ are normalized graph degree,
cross-modal support, and transition novelty, and
$\boldsymbol{\gamma}$ lies on the probability simplex.

Table~\ref{tab:construction_config} collects the numerical settings for candidate construction, retrieval, and local expansion. The event graph and candidate pool are constructed once per video without access to the assessment query or reference labels. Seeds must satisfy both the salience rank and absolute threshold. Bidirectional growth selects the legal extension with the largest gain and stops at the stated gain, gap, duration, or event-count limit. These limits govern candidate construction; they do not replace criterion-specific temporal conditions during execution.
% AUTHOR CHECK: the source confirms grid search for gate thresholds, not for all parameters.
% Final per-family thresholds, composition penalties, and tau_T remain to be supplied.

\begin{table}[htbp]
\centering\small
\caption{Candidate construction and retrieval settings. Entries in each weight vector follow the feature order shown. Durations are in seconds.}
\label{tab:construction_config}
\begin{tabularx}{\linewidth}{>{\raggedright\arraybackslash}p{0.22\linewidth} >{\raggedright\arraybackslash}X >{\raggedright\arraybackslash}p{0.30\linewidth}}
\toprule
Component & Parameter or feature order & Value\\
\midrule
Event graph & Temporal decay $\tau$; minimum affinity & $3.0$; $0.36$\\
& Time, actor, target, relation, transition weights & $(.30,.15,.15,.20,.20)$\\
Seed selection & Reliability, degree, cross-modal support, novelty weights & $(.30,.30,.20,.20)$\\
& Rank fraction; minimum salience; seed cap & $28\%$; $0.28$; $200$\\
Chain growth & Link, actor, target, time, interaction weights & $(.30,.18,.18,.18,.16)$\\
& Redundancy penalty; minimum gain & $0.20$; $0.30$\\
& Maximum step gap; duration; event count & $6$; $20$; $16$\\
Chain scoring & Minimum structural score & $0.25$\\
& Structure, interaction, reliability, diversity weights & $(.40,.20,.30,.10)$\\
Pool selection & Duplicate similarity threshold & $>0.96$\\
& MMR quality / similarity weights & $0.85 / 0.15$\\
Retrieval & Event, actor, relation, time, target, structure, chain weights & $(.20,.15,.15,.15,.10,.15,.10)$\\
& Minimum relevance $R_q(C)$ & $0.15$\\
Local expansion & Beam width; iterations; retained completions & $8$; at most $3$; at most $5$\\
\bottomrule
\end{tabularx}
\end{table}

\subsection{Chain Scores and Pool Diversification}
\label{app:structural-score}
\label{app:chain-scoring}
\label{app:mmr}
Growth and structural aggregation. In chain growth, $\rho(v,C)\in[0,1]$ penalizes redundancy which stops the chain from growing with near-duplicate events so
informative extensions are kept. Bidirectional growth is important
because a reliable response may be detected before the weaker
initiating event is selected as a seed.

Each completed chain is evaluated along four independent structural
axes: temporal continuity $T(C)$, relation consistency $L(C)$,
ordered dyadic transition quality $D(C)$, and generic interaction-role
coverage $E(C)$. Each quantity is a normalized mean or ratio in
$[0,1]$; the role template used by $E(C)$ describes generic
transitions such as initiation--response--follow-up and is not
derived from $q$. For the applicable axes
$\mathcal{D}(C)\subseteq\{T,L,D,E\}$, we summarize structural
consistency by the geometric mean
\begin{equation}
S_{\mathrm{str}}(C)
=\left(\prod_{d\in\mathcal{D}(C)}d(C)\right)^{1/|\mathcal{D}(C)|},
\label{eq:structural_aggregation}
\end{equation}
so that one strong dimension cannot mask a structural failure.

The structural dimensions used in the main text are defined below. For a chain with $n$ ordered events, let $\operatorname{gap}_k$ denote the gap between consecutive events, $b_k$ their explicit relation compatibility, and $A_k$ their retained affinity. Let $\mathcal X(C)$ contain the cross-actor transitions, with transition scores $d_x$. Then
\begin{align}
T(C)&=\frac{1}{n-1}\sum_{k=1}^{n-1}\exp\!\left(-\frac{\operatorname{gap}_k}{\tau_T}\right),
& L(C)&=\frac{1}{n-1}\sum_{k=1}^{n-1}(0.55b_k+0.45A_k),\label{eq:app-structural-components}\\
D(C)&=\frac{1}{|\mathcal X(C)|}\sum_{x\in\mathcal X(C)}d_x,
& E(C)&=\frac{|\mathcal R_{\rm obs}(C)\cap\mathcal R_{\rm exp}(C)|}{|\mathcal R_{\rm exp}(C)|}.\nonumber
\end{align}
Here $\mathcal R_{\rm exp}(C)$ contains generic structural roles, such as initiation, response, and follow-up, rather than criterion-specific roles. Only applicable dimensions enter the geometric structural score defined in the main text. A putative response already present before its trigger receives transition score $0.2$. This is a candidate-ranking penalty.
% AUTHOR CHECK: document the actual applicability and empty-set conventions, and tau_T.

Interaction strength $S_{\mathrm{int}}(C)$ measures the average
affinity of retained cross-actor transitions, while
$S_{\mathrm{rly}}(C)$ robustly aggregates event reliability using
the mean, median, and minimum reliability among core events.
The final term $1-\rho_{\mathrm{in}}(C)$ rewards within-chain
diversity by penalizing redundant observations.
\begin{align}
S_{\rm int}(C)&=\frac{1}{|\mathcal A_{\rm cross}(C)|}\sum_{(i,j)\in\mathcal A_{\rm cross}(C)}A_{ij},\label{eq:app-interaction}\\
S_{\rm rly}(C)&=0.50\operatorname{mean}_{e\in C}r_e+0.30\operatorname{median}_{e\in C}r_e
+0.20\min_{e\in\mathcal E_{\rm core}(C)}r_e.\label{eq:app-reliability}
\end{align}
We set $S_{\rm int}(C)=0$ if no valid cross-actor edge exists. The set $\mathcal E_{\rm core}(C)$ contains events occupying activated core structural roles. The remaining diversity term is $1-\rho_{\rm in}(C)$, where $\rho_{\rm in}(C)$ is the normalized within-chain redundancy ratio. The four aggregation weights are listed in Table~\ref{tab:construction_config}.
% AUTHOR CHECK: supply the operational redundancy definition and empty-core convention.

For duplicate suppression, similarity combines Jaccard overlap of event identifiers, event types, and actors with temporal interval overlap:
\begin{equation}
\operatorname{Sim}(C_1,C_2)=0.55J_{\rm node}+0.20\operatorname{IoU}_t+0.10J_{\rm type}+0.15J_{\rm actor}.
\label{eq:app-chain-sim}
\end{equation}
After near-duplicate collapse, let $S$ denote the selected set.
MMR~\citep{carbonell1998use} ranks each remaining chain by
$0.85S_{\mathrm{chain}}(C)
-0.15\max_{C'\in S}\operatorname{Sim}(C,C')$.

\subsection{Local Expansion and Consistent Composition}
\label{app:retrieval-details}
\label{app:local-expansion}
\label{app:composition}
Criterion conditioning begins after the shared pool has been constructed. Retrieval compares event, actor, relation, temporal, and target requirements, together with structural and chain quality. The feature weights and relevance threshold are given in Table~\ref{tab:construction_config}; the coverage-adjusted ranking function is defined in the main text.

Coverage-adjusted retrieval. Multiplying by coverage prevents a semantically similar chain that
omits the trigger or response from outranking a complete interaction.
Role- and time-diverse retrieval then keeps complementary hypotheses
in the shortlist.

Local expansion features. If only a brief or low-confidence role is missing, a bounded local
search examines existing graph neighbors using temporal
compatibility, relation compatibility, chain relevance, and
missing-role match.

For a currently unbound role, local expansion scores graph-neighbor events by
\begin{equation}
\Phi(v)=\bigl[\phi_{\rm tmp}(v)\phi_{\rm rel}(v)R_q(C)m_{\rm miss}(v)\bigr]^{1/4},
\qquad
S_{\rm exp}(C)=\bigl[S_{\rm str}(C)R_q(C)c_q(C)\bigr]^{1/3},
\label{eq:app-expansion}
\end{equation}
where $m_{\rm miss}(v)$ measures compatibility with the missing role, and $S_{\rm exp}$ reranks completed candidates. Expansion only adds observations already present in the event graph. It can recover an event omitted by retrieval, but cannot recover a behavior that perception never represented.

Search limitations. The greedy search has no global-optimality guarantee.
Exhausting its budget without a witness is a search outcome,
not evidence that the behavior did not occur.

Bundle score components. Let $B=\{C_1,\ldots,C_m\}$ and
$E(B)=\bigcup_{i=1}^{m}E(C_i)$.
The three terms in ~\eqref{eq:bundle_objective} are defined as
\begin{equation}
\begin{aligned}
\operatorname{cov}_q(B)
&=\frac{1}{|\mathcal{R}_q|}
\sum_{r\in\mathcal{R}_q}
\mathbb{I}\!\left[\max_{e\in E(B)}s(e,r)\geq\theta_{\mathrm{bind}}\right],\\
\operatorname{red}(B)
&=\frac{2}{m(m-1)}\sum_{1\leq i<j\leq m}
\frac{|E(C_i)\cap E(C_j)|}{|E(C_i)\cup E(C_j)|},
\qquad m>1,\\
\operatorname{conf}_q(B)
&=\operatorname{clip}_{[0,1]}
\left(\sum_{\phi\in\Phi_q}w_{\phi}\,
\mathbb{I}[\phi(B)=1]\right).
\end{aligned}
\label{eq:bundle_components}
\end{equation}

For a single-chain bundle, we set $\operatorname{red}(B)=0$.
Here $s(e,r)\in[0,1]$ denotes event--role compatibility and
$\theta_{\mathrm{bind}}$ is the binding threshold.
Thus, $\operatorname{cov}_q(B)$ measures the fraction of required
roles supported by accepted event bindings, while
$\operatorname{red}(B)$ penalizes repeated evidence across chains.
Finally, $\Phi_q$ contains the applicable role, participant,
and temporal conflict predicates, with $w_{\phi}\geq0$ denoting
their penalties. These predicates include incompatible reuse of
an event across roles, inconsistent actor or target bindings,
shared responses across distinct triggers, and violations of
the required temporal order.
Table~\ref{tab:binding_conflicts} specifies the conflict families used to test a binding;
only those applicable to the criterion contribute to its conflict
score.
\begin{table}[htbp]
\centering\small
\caption{Conflict families in evidence composition. A failed candidate binding does not itself establish that the video-level criterion is false.}
\label{tab:binding_conflicts}
\begin{tabularx}{\linewidth}{l >{\raggedright\arraybackslash}X}
\toprule
Conflict & Binding condition\\
\midrule
Incompatible role reuse & One event occupies mutually incompatible semantic roles.\\
Actor or target inconsistency & Assigned events violate participant identity, ownership, or target constraints.\\
Shared-response conflict & One response is reused across distinct triggers when separate instances are required.\\
Temporal violation & Assigned events violate the required order or latency condition.\\
\bottomrule
\end{tabularx}
\end{table}

Incremental composition. Starting from the highest-ranked chain, the composer admits a chain only if it gives positive marginal bundle gain and covers a previously unbound required role. It updates bindings, conflicts, and sufficiency after accepted additions. The formal procedure stops at sufficient and conclusive execution, the bundle cap, or the absence of an admissible positive-gain addition. The greedy search has no global-optimality guarantee. Exhausting its budget without a witness is a search outcome, not evidence that the behavior did not occur.
% AUTHOR CHECK: the gate overview exposes insufficiency/non_conclusive/always policies.
% Confirm the evaluated compose_policy and optional completion/override settings.
% Its default max_chains=3 is not evidence that the reported run used K_B=3.

\subsection{QLP Schema and Structural Sufficiency}
\label{app:logic}
\label{app:logic-examples}
A QLP specifies required and optional roles, admissible event types, participant and target constraints, temporal or quantitative predicates, support and refutation conditions, and a logic family. The compiler checks event vocabularies, role references, value ranges, and predicate argument compatibility. These checks establish program validity; fidelity to the assessment rubric is a separate semantic requirement.
% AUTHOR CHECK: add the actual authoring model/prompt and semantic review procedure.

\paragraph{Evidence sufficiency checks.}
The family-conditioned checker receives the QLP, role-to-event bindings, the conflict score, and chain scores. It computes the features in Table~\ref{tab:sufficiency_features}. In particular, evidence quality is the mean score of the participating chains. Required-role coverage, conflict, and evidence quality are compared with the active family thresholds; additional trigger, response, stage-count, or critical-role requirements apply when enabled in that family's configuration.

\begin{table}[htbp]
\centering\small
\caption{Features available to the sufficiency checker. Not every feature is an active constraint for every logic family.}
\label{tab:sufficiency_features}
\begin{tabularx}{\linewidth}{l >{\raggedright\arraybackslash}X}
\toprule
Feature & Definition\\
\midrule
Role coverage & Fraction of QLP-required roles with event bindings.\\
Trigger / response coverage & Coverage within trigger-role and response-role subsets.\\
Critical-role coverage & $0.5\times$ trigger coverage $+0.5\times$ response coverage.\\
Conflict score & Criterion-conditioned conflict in $[0,1]$.\\
Evidence quality & Mean score of chains in the evidence bundle.\\
Stage count & Number of covered role categories.\\
Missing-role count & Number of required roles without bindings.\\
\bottomrule
\end{tabularx}
\end{table}

Let $f(q)$ be the QLP logic family, $Q(B)$ the bundle's mean chain score, and $G_{f(q)}(B)$ the conjunction of any additional enabled requirements. The structural check can be written as
\begin{equation}
\sigma^{\rm str}_q(B)=\mathbf 1\!\left[
\begin{aligned}
c_q(B)&\geq\theta^{\rm cov}_{f(q)},\quad \operatorname{conf}_q(B)\leq\theta^{\rm conf}_{f(q)},\\[-1pt]
Q(B)&\geq\theta^{\rm qual}_{f(q)},\quad G_{f(q)}(B)=1
\end{aligned}\right].
\label{eq:app-family-gate}
\end{equation}
Passing the structural check does not supply a missing predicate argument or override an illegal binding. The AST still evaluates the bound program under three-valued semantics. The checker returns the sufficiency result, family identifier, feature values, missing roles, and failed constraints, making the reason for withholding a symbolic decision explicit.
% AUTHOR CHECK: default/example YAML values are intentionally not reported as final thresholds.

Three-valued execution and decision acceptance. A provisional AST evaluation may be computed to obtain the current binding and unresolved state before the checker is called. The gate controls whether a symbolic result may be accepted; it need not precede every internal AST computation. In EviChain, failure to pass the final sufficiency gate results in an unresolved outcome and triggers conditional verification. Passing the gate permits a determinate AST result to be used but does not force one if required predicates remain unresolved. 

Actions within parent-child interactions may overlap in time; “subsequent occurrence” does not strictly require the preceding action to have concluded entirely. For instance, in video 30304, a child’s manipulation of materials (6.87–7.80 s) overlaps with a caregiver’s adjustment of the same materials (7.47–9.87 s) for 0.33 seconds. Since the latter begins 0.60 seconds after the former, this illustrates the distinction between the sequence of initiation and the complete separation of temporal intervals. Consequently, for a select set of specified temporal relationship categories—where symbolic execution remains indeterminate, at least one existential condition is met, and any failed or unknown conditions pertain exclusively to temporal relationships—the system generates a “provisional support” status. Such a status is accepted only if the role coverage is at least 0.5, the normalized conflict score does not exceed 0.40, and the instance passes all other enabled structural checks.

Scope of evidence sufficiency. The implemented gate checks extracted-evidence structure and quality. It does not directly measure camera or microphone coverage, or whether perception detected every relevant behavior. Three-valued execution preserves unavailable predicate inputs as unknown; structural sufficiency does not certify perceptual completeness.

Under strong Kleene semantics~\citep{kleene1952}, false dominates conjunction and true dominates disjunction; otherwise an unresolved operand propagates unless the other operands determine the result. Negation preserves unknown. For existential criteria, a valid witness can establish support, whereas rejecting one binding or finding no witness in a bounded search cannot by itself establish refutation. Universal support likewise requires the relevant domain to be covered, while an admissible counterexample can establish refutation. Empty trigger sets must follow the criterion's applicability rule. These are requirements on predicate semantics, not additional raw-video observability tests performed by the structural gate.
\FloatBarrier

\subsection{QLP Generation Prompt}
\label{app:qlp_prompt}

To compile natural language criteria and standardized assessment rubrics into executable Question Logic Programs (QLPs), we prompt foundation models with explicit grounding and structural constraints. The partial prompt template is provided below.

\begin{tcolorbox}[
    colback=gray!4,
    colframe=gray!60,
    arc=2mm,
    boxrule=0.8pt,
    left=8pt,
    right=8pt,
    top=8pt,
    bottom=8pt,
    breakable,
    title=\textbf{Prompt Template for Question Logic Program (QLP) Synthesis}
]
\small
\noindent\textbf{\textsf{[SYSTEM PROMPT]}}

\vspace{0.4em}
You are synthesizing an executable Question Logic Program (QLP) for a structured video evidence system.

Convert the question and any supplied assessment rubric into the minimal executable program that preserves their decision criteria. Do not answer the question or output a YES/NO prediction.

Follow these rules:
\begin{enumerate}[leftmargin=1.5em, itemsep=2pt, topsep=2pt]
    \item \textbf{Preserve the criterion.} Include all roles, relations, and conditions required by the question or rubric. Do not add participant states, response stages, target constraints, durations, or aggregation conditions that they do not require.
    \item \textbf{Ground each role.} Specify the participant and observable predicate candidates separately. Use only the supplied event and resolver registries. Do not invent predicates or map an unavailable behavior to a different observable action.
    \item \textbf{Encode required relations explicitly.} Represent temporal order using the supplied operators. For a response required to occur after an initiation, include both roles and \texttt{AFTER(response, initiation)}. Event occurrence alone does not establish their relation.
    \item \textbf{Preserve temporal constraints.} Retain explicitly stated timing requirements. Otherwise, use supplied symbolic temporal profiles where applicable. Do not invent numerical thresholds or extend response windows.
    \item \textbf{Use aggregation only when required.} Include \texttt{COUNT}, \texttt{RATIO}, or \texttt{DURATION} only when the question requires it and the relevant quantities and reference interval can be grounded.
    \item \textbf{Separate support from refutation.} The support program specifies evidence establishing the criterion. A refute program is optional and must describe evidence establishing its negation. Missing support evidence alone is not refutation.
    \item \textbf{Validate the program.} Every required role must have a registered grounding mechanism, and every operator must have valid arguments. Do not silently remove a required condition to make the program executable.
\end{enumerate}

Return one JSON object conforming to the supplied output schema. Do not include explanations outside the JSON or Markdown fences.

\end{tcolorbox}

\subsection{Illustrative Binding Across Two Chains}
\label{app:execution-example}
To illustrate cross-chain binding, we consider a simplified trigger--response example based on item 64 in Table~\ref{tab:criterion_examples}. Suppose chain $C_1$ contains caregiver speech ending at $10.0$ s and chain $C_2$ contains child vocalization beginning at $12.0$ s. The fragment requires a caregiver speech role $r_t$ and a child vocalization role $r_r$, with the local constraint $0\leq s(e_r)-t(e_t)\leq5$ s.

Each chain alone supplies only one of these two roles. Their union permits the binding $\pi(r_t)=e_t$, $\pi(r_r)=e_r$ and a two-second response latency. If the identities and other active conditions are admissible, this pair supplies a local witness. A child vocalization at $9.0$ s does not satisfy this relation for the same trigger. That rejected pair does not establish a negative video-level label: a different response or trigger may still satisfy the criterion. If the response event is unavailable, the local predicate remains unresolved. The item's full support or refutation condition, including any quantifier and applicability rule, must still be evaluated before a final symbolic label is accepted.

% \subsection{Conditional Verification and Trace Interpretation}
% \label{app:conditional-verification}
% The conditional verifier receives the criterion and QLP, selected chains and event observations, role bindings, and AST failure information or unresolved predicates, together with video context. It produces a binary answer for cases that remain unresolved after symbolic processing. The complete evaluation therefore measures binary assessment performance, not final-system abstention.

% The retained trace identifies the selected observations, role assignments, predicate outcomes, and decision source. It supports inspection of how the system reached a prediction. It does not certify perceptual correctness, faithful criterion encoding, or that the verifier's answer follows from the selected evidence. Controlled verifier-input variants and the complete branch must also be distinguished when interpreting experimental gains (Appendix~\ref{app:verifier-protocols}).
% % AUTHOR CHECK: add actual model/version, prompts, sampling/call budgets, decoding,
% % and audio packaging from the evaluated run; the supplied documents do not specify them.
% \FloatBarrier

\section{Additional Results and Protocol Analysis}
\label{app:experiment-provenance}

% Complete-system metrics are computed over all 17,739 video--criterion
% pairs, with macro metrics averaging the positive and negative classes
% rather than the 73 criteria. Symbolic coverage measures the fraction of
% determinate outputs, and answered accuracy measures accuracy on that
% subset. Counting unknowns as incorrect, symbolic accuracy equals
% coverage times answered accuracy (in fractional form).
All results follow the evaluation metrics defined in Appendix~\ref{app:metrics}. The verifier-input ablations use a fixed set of 2,446 symbolic-unknown cases, whereas the full verifier uses its complete evidence package. Differences between these settings are specified in Appendix~\ref{app:verifier_inputs}. The full EviChain configuration retains hand--object, gaze, body-pose, audio, and speech-semantic evidence. The face skill is optional.

% Requires: \usepackage{booktabs,tabularx,array}
% Insert in appendix; replace the label/number as needed.
% Fine-tuning status is based on the available records; historical weight hashes were not fully verified.
\begin{table*}[t]
\centering
\caption{Module identities and configuration of EviChain. Pretrained perception and verification backbones are used with frozen weights; development-set selection of candidate-chain and sufficiency parameters is reported separately. Evaluation uses 243 sessions x 73 criteria (17,739 pairs); the 10 development videos are excluded.}
\label{tab:evichain-implementation}
\scriptsize
\setlength{\tabcolsep}{4pt}
\renewcommand{\arraystretch}{1.15}
\renewcommand{\tabularxcolumn}[1]{m{#1}}
\begin{tabularx}{\textwidth}{@{}>{\raggedright\arraybackslash}m{0.13\textwidth}>{\raggedright\arraybackslash}X>{\raggedright\arraybackslash}m{0.22\textwidth}>{\raggedright\arraybackslash}m{0.24\textwidth}@{}}
\toprule
Module & Model / implementation & PCI-Bench training / selection & Ablation control principle \\
\midrule
Speech and acoustic perception & Qwen3-ASR-1.7B-hf; FSMN-VAD; CAM++; wav2vec2 age/gender model for speaker-role cues. & Frozen; no weight fine-tuning. & Held fixed unless the experiment explicitly changes this perceptual source. \\
Gaze perception & Gazelle (DINOv2 ViT-L/14, with in/out prediction); 2 fps. & Frozen; no weight fine-tuning. & Held fixed unless the experiment explicitly changes this perceptual source. \\
Body and hand perception & RTMW; body-pose sampling: 4 fps. & Frozen; no weight fine-tuning. & Held fixed unless the experiment explicitly changes this perceptual source. \\
Object and hand--object interactions & SAM3, hand tracking, and deterministic interaction/event fusion. & Frozen; no weight fine-tuning. & Held fixed unless the experiment explicitly changes this perceptual source. \\
Face perception (optional) & MediaPipe Face Landmarker; 5 fps. & Frozen; no weight fine-tuning. & Held fixed unless the experiment explicitly changes this perceptual source. \\
QLP compilation & Bailian API deepseek-v4-flash-0731; cached decision specifications compiled into QLPs; automatic checks plus manual inspection of a subset of criteria. & No weight fine-tuning; criteria compiled offline. & QLPs are held fixed across experiments within each dataset. \\
Candidate pool and evidence assembly & Shared graph-growth pool; deterministic QLP-guided retrieval/composition; top-k=16; at most 3 chains; minimum gain=0.08; maximum conflict=0.35. & Candidate construction and scoring parameters selected on the separate 10-video development set; fixed during inference. & Construction controls vary the pool with downstream processing fixed; assembly controls vary composition with the pool fixed. \\
AST execution and sufficiency & Three-valued symbolic execution with family-conditioned
sufficiency checks; compose on non-conclusive results. & Family-specific sufficiency thresholds selected by grid search on the separate 10-video development set.& Execution and gate usage vary in decision-policy controls; symbolic decisions are fixed only in controls that explicitly retain the same symbolic stage. \\
Conditional verifier & Qwen2.5-VL-7B-Instruct. & Frozen; no weight fine-tuning. & Qwen2.5-VL is the default. Verifier identity, invocation scope, or inputs vary only in the corresponding control. \\
\bottomrule
\end{tabularx}
\vspace{3pt}
\begin{minipage}{\textwidth}
\scriptsize

\end{minipage}
\end{table*}

\subsection{Decision Sources and the Coverage Gain from Composition}
\label{app:decision_source}
The pipeline relies primarily on symbolic decisions, with conditional
verification resolving the remaining unknown cases
(Table~\ref{tab:stage_decomposition}). Since the verifier handles only
symbolically unresolved cases, the two branch accuracies describe
different subsets and are not directly comparable.

Shared and newly resolved cases. \label{app:assembly_coverage}
Composition expands symbolic coverage while retaining all top-1-resolved
cases and preserving aggregate accuracy on this shared subset
(Table~\ref{tab:assembly_decision_split}). With perceptual observations
and criterion programs fixed, its lower overall answered accuracy
reflects the inclusion of newly resolved cases with lower accuracy.

\begin{table}[htbp]
\centering\small
\caption{Decision-source decomposition on 17,739 pairs. Share and subset accuracy are percentages; correct predictions are counts.}
\label{tab:stage_decomposition}
\begin{tabular}{lrrrr}
\toprule
Decision source & Pairs & Share & Correct & Subset acc.\\
\midrule
Symbolic execution & 15,293 & 86.21 & 10,663 & 69.72\\
Conditional verifier & 2,446 & 13.79 & 1,737 & 71.01\\
\midrule
Full pipeline & 17,739 & 100.00 & 12,400 & 69.90\\
\bottomrule
\end{tabular}
\end{table}

\begin{table}[htbp]
\centering\small
\caption{Symbolic decision-set breakdown. Ans. Acc. is full composition's accuracy within each resolved subset; top-1 retrieval also achieves 74.17\% on the shared subset. Shares use all 17,739 pairs. Rates are percentages.}
\label{tab:assembly_decision_split}
\begin{tabular}{lrr}
\toprule
Decision subset & Pairs & Ans. Acc.\\
\midrule
Resolved by both & 4,986 & 74.17\\
Resolved only by composition & 10,307 & 67.58\\
Unresolved by both & 2,446 & --\\
\bottomrule
\end{tabular}
\end{table}
\FloatBarrier

\subsection{Performance by Evidence Requirement}
\label{app:performance_by_evidence}
Table~\ref{tab:performance_by_evidence} compares EviChain with TSPM across the criterion groups defined in Appendix~\ref{app:criterion-groups}, reporting group-wise accuracy and macro-F1 averaged over the YES and NO classes. EviChain outperforms TSPM across all three groups, with the largest gains in C3. This pattern is consistent with the value of assembling distributed evidence for criteria requiring global coverage and exclusion. In C1 and C2, larger gains in macro-F1 than in accuracy suggest benefits in class-balanced performance that overall accuracy alone does not capture.

\begin{table}[htbp]
    \centering
    \caption{
        Performance by evidence requirement on PCI-Bench (\%).
        Groups C1--C3 follow Appendix~A.2.
        $\Delta$ denotes the absolute improvement of EviChain over
        TSPM in percentage points. Bold indicates the better result
        for each metric within each group.
    }
    \label{tab:performance_by_evidence}
    \small
    \setlength{\tabcolsep}{8pt}
    \renewcommand{\arraystretch}{1.1}
    \begin{tabular}{lccc ccc}
        \toprule
        & \multicolumn{3}{c}{Acc.}
        & \multicolumn{3}{c}{m-F1} \\
        \cmidrule(lr){2-4}
        \cmidrule(lr){5-7}
        Group
        & TSPM & EviChain & $\Delta$
        & TSPM & EviChain & $\Delta$ \\
        \midrule
        C1
        & 69.14 & \textbf{69.53} & +0.39
        & 55.34 & \textbf{63.01} & +7.67 \\
        C2
        & 60.32 & \textbf{62.10} & +1.78
        & 50.66 & \textbf{58.62} & +7.96 \\
        C3
        & 80.40 & \textbf{87.01} & +6.61
        & 60.61 & \textbf{77.12} & +16.51 \\
        \bottomrule
    \end{tabular}
\end{table}

\subsection{Verifier Inputs}
\label{app:verifier_inputs}

We evaluate six controlled input variants on the same 2,446 symbolic-unknown cases. M1–M6 progressively vary access to the QLP, flat events, structured chains, AST traces, and video, using fixed instructions.

\begin{table}[htbp]
\centering
\caption{
Verifier-input ablation (\%). Results cover 2,446 fixed unknown cases. M1--M6 share prompts and reasoning rules; M3/M4 share events, and M5 adds only AST traces. The full verifier uses the same frozen backbone but receives a richer input configuration, including support/refutation organization, conflict cues. $R^{\pm}$ and F1$^{\pm}$ denote YES/NO recall and F1; M-F1 is their class-averaged F1. Bold indicates the best Acc. and M-F1 among M1--M6. 
% The full verifier uses its full input package and is excluded from highlighting.
}
\label{tab:verifier_inputs_detailed}
\small
\setlength{\tabcolsep}{3pt}
\renewcommand{\arraystretch}{1.08}
\begin{tabular*}{\linewidth}{
@{\extracolsep{\fill}}lrrrrrr@{}
}
\toprule
Verifier input
& Acc.
& $R_{+}$
& $R_{-}$
& F1$_{+}$
& F1$_{-}$
& M-F1 \\
\midrule
M1: Video + question
& 43.21 & 1.15 & 98.67 & 2.25 & 59.98 & 31.12 \\
M2: M1 + QLP
& 45.95 & 32.42 & 63.79 & 40.56 & 50.45 & 45.50 \\
M3: M2 + flat events
& 55.93 & 59.31 & 51.47 & 60.48 & 50.18 & \textbf{55.33} \\
M4: M2 + chains
& 50.29 & 28.04 & 79.62 & 39.08 & 58.01 & 48.54 \\
M5: M4 + AST trace
& \textbf{57.03} & 74.69 & 33.74 & 66.41 & 40.39 & 53.40 \\
M6: M5 w/o video
& 52.66 & 61.25 & 41.33 & 59.54 & 42.96 & 51.25 \\
\midrule
Full verifier
& 71.01 & 79.22 & 60.19 & 75.66 & 64.17 & 69.92 \\
\bottomrule
\end{tabular*}
\end{table}

\subsection{Computational Cost and Cross-Criterion Reuse}
\label{app:efficiency}
Cross-criterion reuse amortizes perception and candidate-pool construction across all 73 criteria, leaving evidence assembly, symbolic execution, and conditional verification as criterion-specific work. Experiments use eight NVIDIA RTX 3090 GPUs with 24\,GB each. Under full module concurrency, estimated perception time averages 131.3\,s per video, while assembly and symbolic execution add 6.62\,s (90.7\,ms per criterion). The combined estimate is approximately 138\,s per video, excluding candidate-pool construction and conditional verification. For comparison, Qwen2.5-VL-7B-Instruct takes approximately 398\,s to process 73 independent requests under the evaluated configuration. These measurements highlight the computational advantages of reusing video-level representations across assessment criteria.

% \section{Limitations}
% \label{app:limitations}

% Our approach has several limitations. Its effectiveness depends on the quality and coverage of upstream perceptual observations, and missed behavioral cues may leave the assembled evidence incomplete. Evaluation is currently limited to PCI-Bench, while system-level comparisons are not compute-matched and statistical uncertainty remains unquantified. Cross-dataset evaluation is constrained by the limited availability of comparable datasets, as recordings involving children and families are subject to privacy and data-sharing restrictions. Future work will investigate generalization across assessment settings, more reliable multimodal perception, and calibrated selective prediction for unresolved cases.

\end{document}